\documentclass[letterpaper]{article} 
\usepackage{aaai2027}  
\usepackage[hyphens]{url}  
\usepackage{graphicx} 
\usepackage{natbib}  
\usepackage{caption} 
\usepackage{algorithm}
\usepackage{algorithmic}

\usepackage{xspace}
\usepackage{amssymb}
\usepackage{multirow}
\usepackage{amsmath}
\usepackage{fvextra}
\usepackage{dsfont}

\usepackage{newfloat}
\usepackage{listings}
\DeclareCaptionStyle{ruled}{labelfont=normalfont,labelsep=colon,strut=off} 
\floatstyle{ruled}
\newfloat{listing}{tb}{lst}{}
\floatname{listing}{Listing}

\usepackage{booktabs}

\title{ChiVI: Plug-and-Play Chirality Injection via Signed-Volume Features \\for Molecular Foundation Models}
\author{
    Runhan Shi\textsuperscript{\rm 1}\equalcontrib, Yi Jiang\textsuperscript{\rm 1,\rm 2}\equalcontrib, Gufeng Yu\textsuperscript{\rm 1}, Letian Chen\textsuperscript{\rm 1, \rm 3}, Zhicheng Zhang\textsuperscript{\rm 1}, Yang Yang\textsuperscript{\rm 1}\corresponding
}
\affiliations{
    \textsuperscript{\rm 1}Institute of Artificial General Intelligence, School of Computer Science, Shanghai Jiao Tong University\\
    \textsuperscript{\rm 2}Global Institute of Future Technology, Shanghai Jiao Tong University\\
    \textsuperscript{\rm 3}Shanghai Innovation Institute\\

    \{han.run.jiangming, lloyd\_jahn, jm5820zz, clt2001, zhicheng.zhang\}@sjtu.edu.cn, yangyang@cs.sjtu.edu.cn
}

\newcommand{\model}{ChiVI\xspace}

\begin{document}

\maketitle

\begin{abstract}
Molecular chirality plays a central role in chemical and biological systems. Capturing chirality in molecular foundation models remains challenging because many pretrained representations lack an explicit mechanism for encoding reflection-sensitive geometry. Existing chirality-aware approaches typically rely on specialized architectures, making their stereochemical mechanisms difficult to transfer across pretrained backbones. We present ChiVI, a plug-and-play framework that injects chirality-aware representations into molecular foundation models. Its chiral cross-product layer constructs reflection-sensitive signed-volume features that are invariant under translations and proper rotations, while providing information that distinguishes mirror-related structures. We establish a benchmark of seven prediction tasks spanning central and axial chirality, covering configuration classification, enantiomer ranking, optical-rotation sign prediction, and electronic circular dichroism (ECD) spectrum prediction. Across three representative molecular foundation models, ChiVI consistently improves each backbone on all seven tasks and achieves performance competitive with specialized chirality-aware architectures.
\end{abstract}

\begin{links}
    \link{Code}{https://github.com/Meteor-han/ChiVI}
\end{links}

\section{Introduction}
Chiral molecules are common in biology and medicinal chemistry. A chiral molecule and its non-superimposable mirror image form a pair of enantiomers. The two share the same molecular connectivity but can exhibit markedly different chemical and biological effects \cite{chirality,intramolecular_1}. For example, thalidomide enantiomers differ in pharmacological activity and toxicity, and their interconversion in biological systems further complicates the relationship between stereochemical configuration and biological effect \cite{hutt1996drug,eriksson1995thalidomide}. Similarly, esomeprazole, the $(S)$-enantiomer of omeprazole, reduces the interindividual metabolic variability associated with the racemate \cite{olbe2003proton}. More broadly, many approved drugs contain chiral elements, and their stereoisomers can differ in efficacy, toxicity, metabolism, and binding affinity \cite{drug_3,drug_1,binding_1}. Accurately representing chirality is therefore essential for computational drug discovery.
\begin{figure}[t]
    \centering
    \includegraphics[width=\columnwidth]{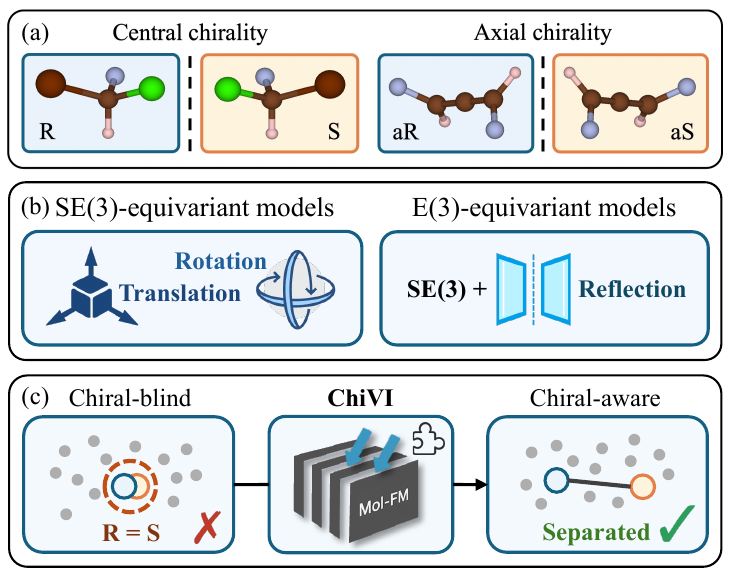}
    \caption{Overview of chirality, equivariance properties, and the \model module. (a) Two common types of chirality: central and axial chirality. (b) Comparison between SE(3)- and E(3)-equivariant models. (c) The role of \model: injecting chirality-aware representations into molecular foundation models.}
    \label{fig:overview}
\end{figure}

Geometric molecular learning commonly incorporates rigid-motion symmetries through invariant or equivariant architectures, including approaches based on spherical harmonics, irreducible representations, and invariant message passing \cite{Thomas2018TensorFN,fuchs2020se3transformers,e3nn,equiformer,escn,batzner2022e3}. Chirality, however, requires distinguishing proper from improper Euclidean transformations: translations and rotations preserve stereochemical identity, whereas a reflection can map a molecule to its enantiomer. Consequently, representations that are invariant to the full E(3) group, or models whose predictions depend exclusively on reflection-even quantities such as distances and angles, cannot in general distinguish mirror-image structures. Prior work establishes this limitation for widely used classes of 3D molecular models and reflection-invariant representations \cite{satorras2021en,adams2022learning,dumitrescu2025eequivariant}.

Chirality-aware molecular models address this limitation through stereochemical labels, oriented geometric features, or other reflection-sensitive inductive biases \cite{Pattanaik2020MessagePN,adams2022learning,Liu_Wang_Vu_Moretti_Bodenheimer_Meiler_Derr_2023,chienn,Yan2025}. However, these models are typically trained from scratch on task-specific data and therefore cannot draw on the chemical knowledge acquired through large-scale pretraining.
By contrast, molecular foundation models learn transferable chemical representations from large-scale pretraining and support applications such as property prediction, force-field approximation, and molecular generation \cite{moleculenet,unimol,unimol2,uma,dpa3,Batatia2025}. Yet pretraining alone does not ensure reflection-sensitive representations. 
Some molecular foundation models retain explicit directional features alongside scalar atom features. UMA \cite{uma}, for example, exposes vector-like $l{=}1$ channels that rotate with the molecular geometry and can retain orientation information useful for discriminating chirality, whereas Uni-Mol2 \cite{unimol2} and DPA3 \cite{dpa3} provide mainly scalar or invariant representations and construct no explicit reflection-odd signal. This limitation restricts the use of molecular foundation models in chirality-dependent applications despite their broad chemical knowledge. 
Figure~\ref{fig:overview} summarizes the two chirality types, the mismatch between E(3)- and SE(3)-equivariant models, and our plug-and-play solution.

To bridge this gap, we propose \model (\textbf{Chi}rality-aware signed-\textbf{V}olume \textbf{I}njection), a plug-and-play framework that injects reflection-sensitive geometric signals into molecular foundation models. Its chiral cross-product layer uses scalar triple products to construct geometric and priority-weighted signed-volume features, yielding chiral signals that remain invariant under proper rotations and change sign under reflections. In this way, \model combines reflection-sensitive molecular representations with the transferable chemical knowledge acquired during pretraining. Our main contributions are as follows:

\begin{enumerate}
\item To our knowledge, \model is the first plug-and-play chirality-injection framework designed for pretrained molecular foundation models, adding chiral signals without altering the architecture of the pretrained backbone.
\item We design a chiral cross-product layer that constructs geometric and priority-weighted signed-volume features from scalar triple products, enabling reflection-sensitive information to be injected into pretrained backbones.
\item We evaluate \model on seven tasks spanning central and axial chirality, including two newly constructed datasets for axial chirality. Across three representative molecular foundation models, \model consistently improves every backbone on all seven tasks.
\end{enumerate}

\section{Related Work}

\paragraph{Geometric molecular models and chirality.}
Geometric molecular models encode translation, rotation, and permutation symmetries using invariant or equivariant architectures.
SE(3)-equivariant models typically propagate irreducible directional features using spherical harmonics up to a maximum order $l_{\max}$ \cite{Thomas2018TensorFN,fuchs2020se3transformers,e3nn,equiformer,escn,cen2024high,lin2026reducing}.
Their ability to distinguish enantiomers is determined by how the architecture behaves under parity transformations.
Reflection-even inputs such as interatomic distances and bond angles are identical for mirror structures \cite{satorras2021en,adams2022learning,dumitrescu2025eequivariant}.
By contrast, directional channels, higher-order tensor products, or oriented torsion information can in principle preserve handedness.
SphereNet \cite{liu2022spherical} incorporates torsional information through spherical message passing.
Among molecular foundation models, this distinction separates UMA \cite{uma}, Elements \cite{li2026agentic}, and Suiren \cite{an2026suiren}, which retain directional features, from Uni-Mol2 \cite{unimol2} and DPA3 \cite{dpa3}, which operate predominantly on invariant scalar features, motivating a reflection-odd mechanism that can be shared across backbones.

\paragraph{Chirality-aware molecular learning.}
Traditional cheminformatics represents stereochemistry using Cahn--Ingold--Prelog (CIP) labels, three-dimensional descriptors, signed volumes, and mixed-product features \cite{cip,desc_0,desc_1,desc_2,Orsi2024,Shi2025ChiralFinder}.
Among machine-learning-based models, Tetra-DMPNN \cite{Pattanaik2020MessagePN}, ChiENN \cite{chienn}, and ChiGNN \cite{Yan2025} introduce order-sensitive or asymmetric neighborhood aggregation, while ChIRo \cite{adams2022learning} encodes torsional geometry. MolKGNN \cite{Liu_Wang_Vu_Moretti_Bodenheimer_Meiler_Derr_2023} and HAGO-Net \cite{pei2024hago} use the sign of a local volume to encode handedness. ECDFormer \cite{spectra} predicts ECD spectra from chirality-sensitive features, ChiralCat \cite{PENG2025100091} classifies chirality types with learnable queries, and ChiDeK \cite{Shi2026LearningMC} introduces determinant-based stereogenic encodings.
Although effective, these methods generally rely on specific input representations, message-passing schemes, or standalone task architectures. QMP \cite{yue2024plug} provides a plug-and-play message-passing module for molecular conformations.
A unified mechanism for injecting explicit reflection-odd information into pretrained molecular models remains lacking.

\section{Method}

\subsection{Problem Formulation}

Let $\mathcal{M}=(\mathcal{G},\mathbf{R})$ denote a three-dimensional molecule, where $\mathcal{G}=(\mathcal{V},\mathcal{E})$ is the molecular graph (atoms and chemical bonds) and $\mathbf{R}=[\mathbf{r}_1,\ldots,\mathbf{r}_N]^\top\in\mathbb{R}^{N\times 3}$ contains the atomic coordinates. Because all geometric terms below use relative coordinates, translations are omitted from the notation. For $A\in O(3)$, write $A\mathcal{M}=(\mathcal{G},\mathbf{R}A^\top)$. A chirality-sensitive target $F^\star$ is invariant to proper rotations but distinguishes structures related by an improper transformation $P$:
\begin{equation}
\begin{aligned}
    F^\star(A\mathcal{M})=F^\star(\mathcal{M})
    &\quad \forall A\in SO(3),\\
    F^\star(P\mathcal{M})\neq F^\star(\mathcal{M})
    &\quad \text{for some } P\in O(3),\ \det(P)=-1.
\end{aligned}
    \label{eq:chiral_task}
\end{equation}

Let $f_\theta$ and $\mathbf{z}_\theta(\mathcal{M})$ denote a pretrained molecular foundation model and its molecular representation, respectively. Large-scale pretraining can provide transferable chemical representations, but does not ensure that mirror-related structures are separated. After augmenting $f_\theta$ with parameters $\phi$, let $\mathbf{z}_{\theta,\phi}$ denote the resulting representation. We define the normalized mirror distance as
\begin{equation}
D_{\theta,\phi}(\mathcal{M},P\mathcal{M})
=
\frac{
\left\|
\mathbf{z}_{\theta,\phi}(P\mathcal{M})
-
\mathbf{z}_{\theta,\phi}(\mathcal{M})
\right\|_2
}{
\tfrac{1}{2}\left(
\left\|\mathbf{z}_{\theta,\phi}(P\mathcal{M})\right\|_2
+
\left\|\mathbf{z}_{\theta,\phi}(\mathcal{M})\right\|_2
\right)+\delta
}.
\label{eq:normalized_mirror_distance}
\end{equation}
For a given $\epsilon>0$, we say that the pair is $\epsilon$-separated if
$D_{\theta,\phi}(\mathcal{M},P\mathcal{M})>\epsilon$ where $\delta$ prevents division by zero.

\subsection{Chirality-Aware Signal}

For three vectors $\mathbf{a},\mathbf{b},\mathbf{c}\in\mathbb{R}^3$, we use
$\tau(\mathbf{a},\mathbf{b},\mathbf{c})$ to denote their scalar triple product:
\begin{equation}
    \tau(\mathbf{a},\mathbf{b},\mathbf{c})
    =
    \det[\mathbf{a},\mathbf{b},\mathbf{c}]
    =
    (\mathbf{a}\times\mathbf{b})^\top\mathbf{c}.
    \label{eq:triple_product}
\end{equation}
It equals the signed volume of the parallelepiped spanned by the three vectors and is a standard reflection-odd (parity-odd) scalar descriptor for chirality \cite{chirality,Shi2025ChiralFinder}.

\paragraph{Proposition 1.}
For any $A\in O(3)$ and any $\mathbf{a},\mathbf{b},\mathbf{c}\in\mathbb{R}^3$,
\begin{equation}
    \tau(A\mathbf{a},A\mathbf{b},A\mathbf{c})
    =
    \det(A)\tau(\mathbf{a},\mathbf{b},\mathbf{c}).
    \label{eq:triple_product_parity}
\end{equation}
Thus $\tau$ is invariant under $SO(3)$ rotations and changes sign under reflections.

\emph{Proof.}
Writing the three vectors as columns gives
$[A\mathbf{a},A\mathbf{b},A\mathbf{c}]=A[\mathbf{a},\mathbf{b},\mathbf{c}]$.
Taking determinants yields
$\det(A[\mathbf{a},\mathbf{b},\mathbf{c}])=\det(A)\det[\mathbf{a},\mathbf{b},\mathbf{c}]$.
\hfill$\square$

\subsection{Architecture Overview}

\begin{figure*}[t]
    \centering
    \includegraphics[width=\textwidth]{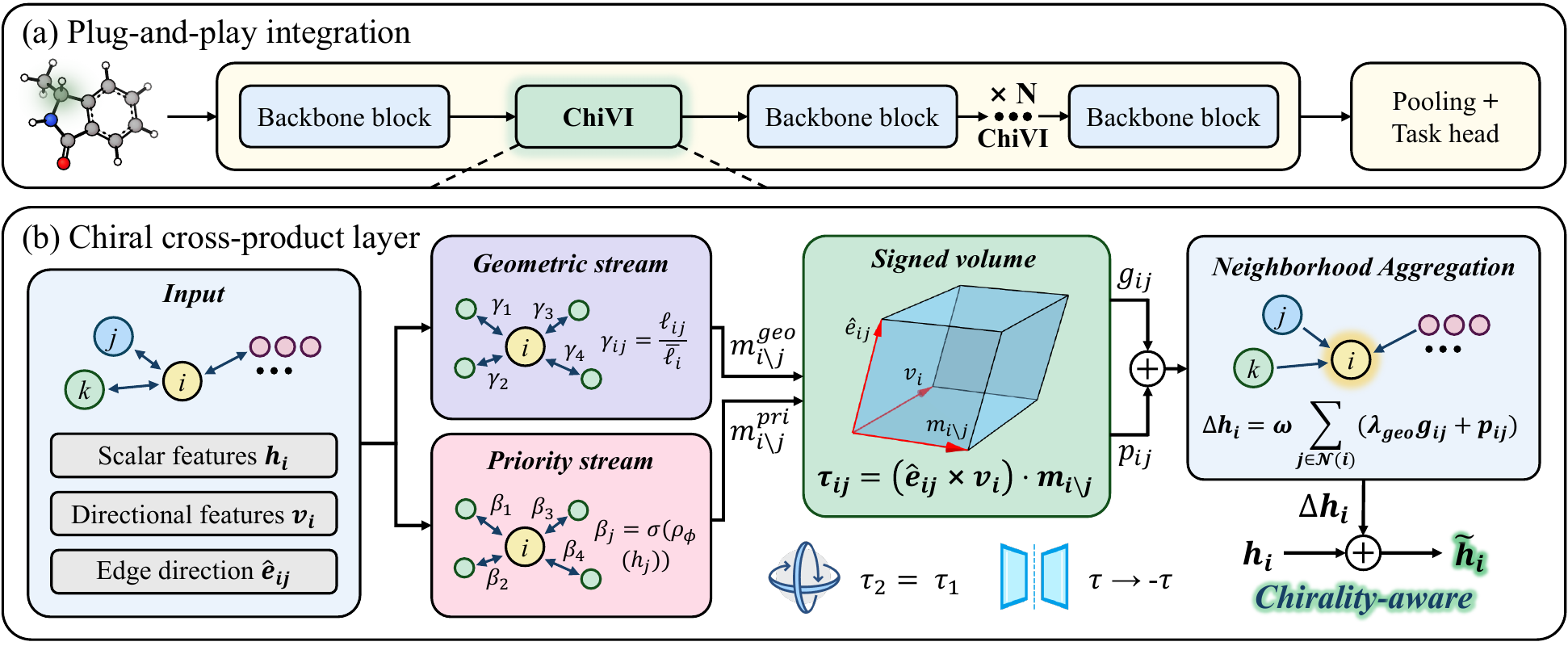}
    \caption{Architecture of \model. (a) Chiral cross-product layers are inserted between pretrained blocks as plug-and-play modules. (b) The geometric and priority-weighted components construct complementary signed volumes from scalar triple products and inject them residually into the original representations.}
    \label{fig:method}
\end{figure*}

Figure~\ref{fig:method} presents the overall architecture of \model. It augments selected layers of a pretrained molecular model with reflection-sensitive signals.
Each chiral cross-product layer uses local three-dimensional geometry and directional features to encode handedness into the molecular representation without changing the pretrained backbone blocks.
Its geometric and priority-weighted components yield complementary signed-volume features derived from scalar triple products, and the updated representation is then passed to the subsequent backbone blocks.

\subsection{Directional Features}

\model is inserted after selected message-passing or transformer blocks.
At an augmented layer, the backbone provides scalar node features $\mathbf{h}_i\in\mathbb{R}^C$.
The chiral layer also uses a directional feature $\mathbf{v}_i^{(c)}\in\mathbb{R}^3$ for each node $i$ and channel $c$.
Let $\mathcal{N}(i)$ be the neighbors of $i$ in the chemical connectivity graph. With $\varepsilon>0$ a small constant added throughout for numerical stability, the normalized edge direction is
\begin{equation}
    \hat{\mathbf{e}}_{ij}
    =
    \frac{\mathbf{r}_j-\mathbf{r}_i}
         {\|\mathbf{r}_j-\mathbf{r}_i\|_2+\varepsilon}.
    \label{eq:edge_direction}
\end{equation}

For an equivariant backbone with spherical harmonic features, $\mathbf{h}_i$ is the $l{=}0$ component and $\mathbf{v}_i^{(c)}$ is read from the corresponding $l{=}1$ channel.
For scalar-node backbones, we construct the directional feature from scalar features and local edge directions.
Specifically, we map each neighboring scalar representation to channel-wise nonnegative coefficients as
\begin{equation}
    \alpha_{j}^{(c)}
    =
    \left|
    \mathbf{w}_{\mathrm{dir},c}^{\top}\mathbf{h}_j
    +b_{\mathrm{dir},c}
    \right|,
\end{equation}
where $\mathbf{w}_{\mathrm{dir},c}$ and $b_{\mathrm{dir},c}$ are learnable parameters. We then average the weighted edge directions to obtain
\begin{equation}
    \mathbf{v}_i^{(c)}
    =
    \frac{1}{\max(|\mathcal{N}(i)|,1)}
    \sum_{j\in\mathcal{N}(i)}
    \alpha_{j}^{(c)}\hat{\mathbf{e}}_{ij}.
    \label{eq:directional_feature}
\end{equation}

\subsection{Chiral Cross-Product Layer}

This layer constructs a channel-wise chiral signal $\Delta\mathbf{h}_i\in\mathbb{R}^C$ for each node and injects it into the scalar state through residual addition.
For each edge $(i,j)$, the layer compares the current bond direction with the remaining local neighborhood.
The current edge is excluded because its self-contribution to the triple product is identically zero and would only dilute the remaining-neighbor reference through normalization.
If $|\mathcal{N}(i)|<2$, the corresponding aggregate is set to zero.

\paragraph{Geometric component.}
Let $d_i=|\mathcal{N}(i)|$. The leave-one-out reference direction is the uniform mean of the remaining normalized edge directions:
\begin{equation}
    {\mathbf{m}}^{\mathrm{geo}}_{i\setminus j}
    =
    \frac{1}{\max(d_i-1,1)}
    \sum_{k\in\mathcal{N}(i),\,k\neq j}\hat{\mathbf{e}}_{ik}.
    \label{eq:geo_reference}
\end{equation}
We weight each edge contribution by its length relative to the local mean:
\begin{equation}
\begin{aligned}
    \ell_{ij}
    &=\|\mathbf{r}_j-\mathbf{r}_i\|_2,\quad
    \bar{\ell}_i
    =\frac{1}{\max(d_i,1)}
      \sum_{k\in\mathcal{N}(i)}\ell_{ik},\\
    \gamma_{ij}
    &=\frac{\ell_{ij}}{\max(\bar{\ell}_i,\varepsilon)}.
\end{aligned}
    \label{eq:relative_length}
\end{equation}
The geometric component for channel $c$ is then
\begin{equation}
    g_{ij}^{(c)}
    =
    \gamma_{ij}\,
    \tau\!\left(
    \hat{\mathbf{e}}_{ij},
    \mathbf{v}_i^{(c)},
    {\mathbf{m}}^{\mathrm{geo}}_{i\setminus j}
    \right).
    \label{eq:geo_term}
\end{equation}
For a neighbor pair $(j,k)$, the two ordered contributions sum to a term proportional to
$(\gamma_{ij}-\gamma_{ik})
\tau(\hat{\mathbf{e}}_{ij},\mathbf{v}_i^{(c)},\hat{\mathbf{e}}_{ik})$. Because $\gamma_{ij}$ depends only on distances, it remains unchanged under rotations and reflections.

\paragraph{Priority-weighted component.}
Stereochemical assignment also depends on the chemical identities and relative priorities of the substituents \cite{cip,iupac2013nomenclature}.
Motivated by CIP priority assignment, we introduce a learnable weighting mechanism that conditions the geometric term on the chemical environment of each neighboring atom, rather than implementing the CIP rules explicitly.
For each neighbor $j$ of atom $i$, we compute a scalar relevance weight from its contextualized representation:
\begin{equation}
    \beta_{j}
    =
    \sigma\!\left(\rho_\phi(\mathbf{h}_j)\right),
    \label{eq:priority_weight}
\end{equation}
where $\rho_\phi$ is a multilayer perceptron and $\sigma$ denotes the sigmoid function.
For each directed edge $(i,j)$, the weights of the remaining neighbors define a weighted reference vector:
\begin{equation}
    {\mathbf{m}}^{\mathrm{pri}}_{i\setminus j}
    =
    \frac{
    \sum_{k\in\mathcal{N}(i),\,k\neq j}
    \beta_{k}\hat{\mathbf{e}}_{ik}}
    {\sum_{k\in\mathcal{N}(i),\,k\neq j}\beta_{k}+\varepsilon}.
    \label{eq:priority_reference}
\end{equation}
The priority-weighted chiral signal is then defined as
\begin{equation}
    p_{ij}^{(c)}
    =
    \beta_{j}\,
    \tau\!\left(
    \hat{\mathbf{e}}_{ij},
    \mathbf{v}_i^{(c)},
    {\mathbf{m}}^{\mathrm{pri}}_{i\setminus j}
    \right).
    \label{eq:priority_term}
\end{equation}
This construction preserves reflection sensitivity and allows the weights to depend on chemical substituent context.

\paragraph{Aggregation.}
The node-level chiral signal is
\begin{equation}
    \Delta h_i^{(c)} 
    = 
    \omega^{(c)} \sum_{j\in\mathcal{N}(i)} 
    \left( 
        \lambda_{\mathrm{geo}}^{(c)}g_{ij}^{(c)} 
        + 
        p_{ij}^{(c)} 
    \right),
    \label{eq:chiral_signal}
\end{equation}
where $\omega^{(c)}$ and $\lambda_{\mathrm{geo}}^{(c)}$ are learnable channel-wise coefficients. The layer then applies the residual update
\begin{equation}
    \tilde{\mathbf{h}}_i = \mathbf{h}_i + \Delta \mathbf{h}_i.
    \label{eq:residual_injection}
\end{equation}
At every selected injection point, the updated representation is passed to the next pretrained block.

\begin{table*}[ht]
    \centering

    \begin{tabular}{lccccccc}
        \toprule
        \multirow{3}{*}{Method}
        & \multicolumn{4}{c}{Axial Chirality}
        & \multicolumn{3}{c}{Central Chirality} \\
        \cmidrule(lr){2-5}\cmidrule(lr){6-8}
        & aR/aS & Ranking & Rotation & ECD
          & R/S & Ranking & ECD \\
        & Acc. $\uparrow$ & Rank Acc. $\uparrow$ & Sign Acc. $\uparrow$ & Sign Acc. $\uparrow$
        & Acc. $\uparrow$ & Rank Acc. $\uparrow$ & Sign Acc. $\uparrow$ \\
        \midrule
        \multicolumn{8}{l}{\textit{General-purpose LLMs}} \\
        \midrule
        GPT-5.6-Sol & $56.6$ & $47.8$ & $55.8$ & $45.7$ & $96.0^*$ & $47.0^*$ & $45.5^*$ \\
        Claude-Opus-4.8 & $90.8$ & $43.4$ & $48.3$ & $33.3$ & $100.0^*$ & $57.0^*$ & $39.7^*$ \\
        \midrule
        \multicolumn{8}{l}{\textit{General-purpose molecular and chirality-specialized models}} \\
        \midrule
        DimeNet++ & $50.0 \pm 0.0$ & $47.8 \pm 0.0$ & $50.0 \pm 0.0$ & $50.0 \pm 0.1$ & $65.7 \pm 2.9$ & $58.4 \pm 0.2$ & $50.0 \pm 0.0$ \\
        Tetra-DMPNN (c) & $50.0 \pm 0.1$ & $47.8 \pm 0.0$ & $50.0 \pm 0.0$ & $51.1 \pm 0.2$ & $99.7 \pm 0.1$ & $70.1 \pm 0.5$ & $50.2 \pm 0.2$ \\
        Tetra-DMPNN (p) & $50.0 \pm 0.1$ & $47.8 \pm 0.0$ & $50.0 \pm 0.0$ & $49.8 \pm 0.2$ & $99.7 \pm 0.1$ & $67.6 \pm 0.6$ & $50.0 \pm 0.0$ \\
        SphereNet & $50.0 \pm 0.0$ & $59.4 \pm 2.0$ & $50.0 \pm 0.0$ & $51.1 \pm 0.8$ & $98.2 \pm 0.2$ & $68.6 \pm 0.3$ & $50.0 \pm 0.2$ \\
        ChIRo & $50.0 \pm 0.1$ & $47.8 \pm 0.0$ & $50.0 \pm 0.1$ & $58.4 \pm 3.9$ & $98.5 \pm 0.2$ & $72.0 \pm 0.5$ & $50.0 \pm 0.0$ \\
        ECDFormer & $53.5 \pm 0.3$ & $55.1 \pm 2.0$ & $50.0 \pm 0.0$ & $49.9 \pm 0.8$ & $92.3 \pm 1.2$ & $58.6 \pm 0.3$ & $52.0 \pm 0.1$ \\
        ChiGNN & $50.2 \pm 0.1$ & $47.8 \pm 0.0$ & $50.0 \pm 0.0$ & $50.0 \pm 0.1$ & $84.5 \pm 0.9$ & $59.6 \pm 0.4$ & $50.0 \pm 0.0$ \\
        ChiDeK & $90.3 \pm 0.4$ & $60.8 \pm 3.5$ & $69.2 \pm 0.5$ & $70.7 \pm 0.3$ & $\mathbf{99.8 \pm 0.1}$ & $\mathbf{72.8 \pm 0.2}$ & $52.2 \pm 0.3$ \\
        \midrule
        \multicolumn{8}{l}{\textit{Molecular foundation models}} \\
        \midrule
        UMA & $90.8 \pm 0.8$ & $82.6 \pm 4.3$ & $79.2 \pm 0.8$ & $70.2 \pm 1.1$ & $95.0 \pm 0.3$ & $68.3 \pm 0.4$ & $55.7 \pm 2.4$ \\
        + \model & $\mathbf{91.9 \pm 0.5}$ & $\mathbf{84.1 \pm 2.5}$ & $\mathbf{82.5 \pm 0.8}$ & $\mathbf{71.9 \pm 2.2}$ & $98.3 \pm 0.1$ & $69.6 \pm 0.4$ & $\mathbf{57.8 \pm 0.6}$ \\
        \midrule
        Uni-Mol2 & $50.3 \pm 0.5$ & $58.0 \pm 2.5$ & $50.0 \pm 0.8$ & $50.0 \pm 0.0$ & $52.5 \pm 0.3$ & $50.1 \pm 0.5$ & $50.0 \pm 0.0$ \\
        + \model & $87.5 \pm 0.8$ & $66.7 \pm 2.5$ & $72.5 \pm 0.8$ & $64.5 \pm 5.5$ & $98.1 \pm 0.1$ & $68.9 \pm 1.2$ & $54.1 \pm 2.3$ \\
        \midrule
        DPA3 & $50.0 \pm 0.8$ & $56.5 \pm 4.3$ & $50.0 \pm 0.8$ & $49.6 \pm 1.6$ & $50.1 \pm 0.3$ & $51.0 \pm 0.5$ & $50.0 \pm 0.0$ \\
        + \model & $88.6 \pm 0.5$ & $62.3 \pm 2.5$ & $70.8 \pm 0.8$ & $64.4 \pm 3.8$ & $85.6 \pm 0.3$ & $55.7 \pm 0.7$ & $56.0 \pm 0.1$ \\
        \bottomrule
    \end{tabular}
    \caption{Main results on seven central- and axial-chirality tasks. Each molecular foundation model is compared with its \model-augmented counterpart. The LLMs are evaluated on the full axial test sets and 100 sampled enantiomer pairs ($^*$) for each central task. Bold denotes the best full-data molecular-model result on each task. Higher is better for all metrics (\%).}
    \label{tab:main_results}
\end{table*}

\subsection{Reflection Sensitivity and Mirror Separation}

\model is designed to preserve the rigid-motion invariance of the backbone while making mirror-related structures distinguishable.
The following statement gives a sufficient condition under which a single chiral injection produces a reflection-odd signal.

\paragraph{Proposition 2 (reflection response of one chiral signal).}
Let $A\in O(3)$. At a given injection point, assume that the edge directions $\hat{\mathbf{e}}_{ij}$ and directional features $\mathbf{v}_i^{(c)}$ transform as polar vectors under $A$, and that the scalar coefficients $\beta_{j}$, $\lambda_{\mathrm{geo}}^{(c)}$, and $\omega^{(c)}$ are invariant under $A$. The relative-length factors $\gamma_{ij}$ in Eq.~\ref{eq:relative_length} are invariant because they depend only on distances.
For scalar backbones, these assumptions hold at an injection point when the incoming scalar features used to construct the directional features and priority scores are reflection-invariant.
Then
\begin{equation}\label{eq:component_parity}
\begin{aligned}
    g_{ij}^{(c)}(A\mathcal{M})
    &=\det(A)g_{ij}^{(c)}(\mathcal{M}),\\
    p_{ij}^{(c)}(A\mathcal{M})
    &=\det(A)p_{ij}^{(c)}(\mathcal{M}),
\end{aligned}
\end{equation}
and therefore $\Delta\mathbf{h}_i(A\mathcal{M})=\det(A)\Delta\mathbf{h}_i(\mathcal{M})$.
Thus the injected chiral signal is invariant to proper rotations and changes sign under reflection.

\emph{Proof.}
Distances and degrees are invariant under $O(3)$, so $\gamma_{ij}(A\mathcal{M})=\gamma_{ij}(\mathcal{M})$.
By assumption, the priority scores $\beta_{j}$ are invariant. Hence the numerator of ${\mathbf{m}}^{\mathrm{pri}}_{i\setminus j}$ transforms as a vector and its denominator remains an invariant scalar.
The uniform geometric reference transforms in the same way because it is an average of edge directions with an invariant denominator.
Therefore,
\begin{equation}\label{eq:reference_equivariance}
\begin{aligned}
    {\mathbf{m}}^{\mathrm{geo}}_{i\setminus j}(A\mathcal{M})
    &=A{\mathbf{m}}^{\mathrm{geo}}_{i\setminus j}(\mathcal{M}),\\
    {\mathbf{m}}^{\mathrm{pri}}_{i\setminus j}(A\mathcal{M})
    &=A{\mathbf{m}}^{\mathrm{pri}}_{i\setminus j}(\mathcal{M}).
\end{aligned}
\end{equation}
Applying Proposition~1 to the scalar triple products in both components gives
\begin{equation}
\begin{aligned}
g_{ij}^{(c)}(A\mathcal{M})
&=\gamma_{ij}\tau(A\hat{\mathbf{e}}_{ij},A\mathbf{v}_i^{(c)},
A{\mathbf{m}}^{\mathrm{geo}}_{i\setminus j})\\
&=\det(A)g_{ij}^{(c)}(\mathcal{M}),\\
p_{ij}^{(c)}(A\mathcal{M})
&=\beta_{j}\tau(A\hat{\mathbf{e}}_{ij},A\mathbf{v}_i^{(c)},
A{\mathbf{m}}^{\mathrm{pri}}_{i\setminus j})\\
&=\det(A)p_{ij}^{(c)}(\mathcal{M}).
\end{aligned}
\end{equation}
The channel-wise coefficients $\lambda_{\mathrm{geo}}^{(c)}$ and $\omega^{(c)}$ are invariant by assumption, and summation over neighbors preserves the same factor.
\hfill$\square$

\paragraph{Mirror separation.}
If the incoming scalar state at an injection point is reflection-even, the direct residual update separates a mirror pair whenever the chiral signal is nonzero.
Formally, for a reflection $P$, suppose $\mathbf{h}_i(P\mathcal{M})=\mathbf{h}_i(\mathcal{M})$ and the conditions of Proposition~2 hold.
Then
\begin{equation}
\begin{aligned}
    \tilde{\mathbf{h}}_i(\mathcal{M})
    -
    \tilde{\mathbf{h}}_i(P\mathcal{M})
    &=
    \Delta\mathbf{h}_i(\mathcal{M})
    -
    \Delta\mathbf{h}_i(P\mathcal{M})\\
    &=2\Delta\mathbf{h}_i(\mathcal{M}).
\end{aligned}
    \label{eq:mirror_separation}
\end{equation}
Consequently, Proposition~2 applies directly to an injection whose incoming scalar features are reflection-even. Later injections remain rotation-invariant but are not generally guaranteed to produce a purely reflection-odd signal.

\section{Experiments}

\subsection{Experimental Setup}
\paragraph{Datasets.}
We consider seven chirality-sensitive tasks spanning central and axial chirality.
For central chirality, we use the R/S configuration classification and enantiomer docking-affinity ranking datasets from ChIRo \cite{adams2022learning}, together with the ECD spectrum prediction dataset from CMCDS \cite{Long2025,spectra}.
For axial chirality, we construct datasets for aR/aS configuration classification and enantiomer docking-affinity ranking, and adopt the optical-rotation sign classification and ECD spectrum prediction datasets from ACMP \cite{Shi2026LearningMC}. 
For the ECD tasks, the models predict the number, positions, and signs of the peaks. The main text reports peak-sign accuracy because it is the chirality-sensitive component of the prediction.
See Appendix~A for more details.
\begin{figure*}[t]
    \centering
    \includegraphics[width=1\textwidth]{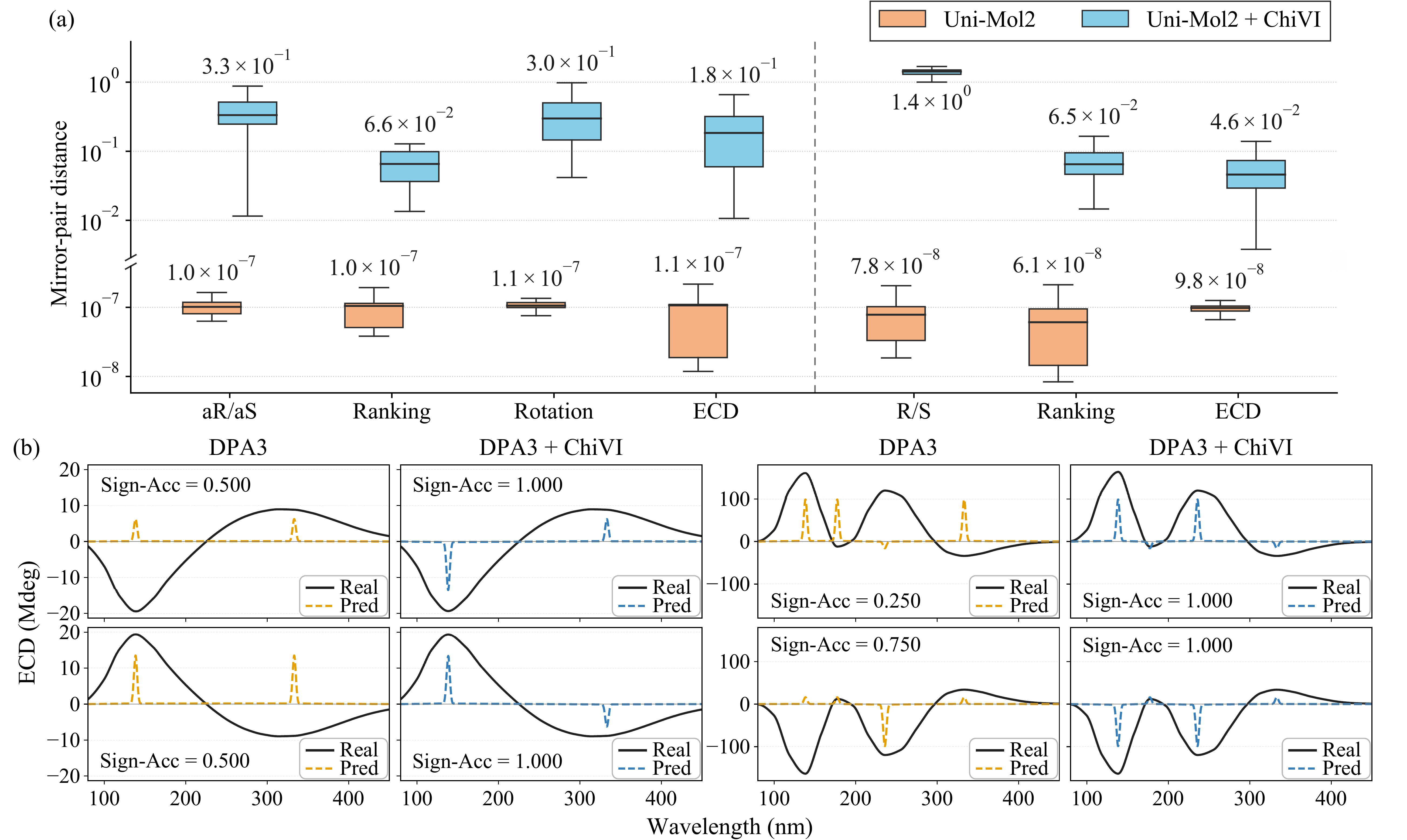}
    \caption{Representation and prediction analysis. (a) Normalized representation distances between enantiomer pairs for Uni-Mol2 (orange) and Uni-Mol2+\model (blue) across the four axial-chirality tasks (left) and three central-chirality tasks (right). (b) Representative ECD predictions with DPA3 and DPA3+\model for central- and axial-chirality enantiomer pairs.}
    \label{fig:visual}
\end{figure*}

\paragraph{Baselines.}
We evaluate \model on three representative molecular foundation models with distinct geometric designs: UMA \cite{uma}, Uni-Mol2 \cite{unimol2}, and DPA3 \cite{dpa3}.
For each backbone, we compare \model-augmented fine-tuning with direct fine-tuning of the same model.
We further compare against the general-purpose 3D molecular models DimeNet++ \cite{gasteiger_dimenetpp_2020} and SphereNet \cite{liu2022spherical}, as well as specialized chirality-aware methods, including the concatenation (c) and permutation (p) variants of Tetra-DMPNN \cite{Pattanaik2020MessagePN}, ChIRo \cite{adams2022learning}, ECDFormer \cite{spectra}, ChiGNN \cite{Yan2025}, and ChiDeK \cite{Shi2026LearningMC}.
See Appendix~B for implementation details.

\subsection{Main Results}
Table~\ref{tab:main_results} summarizes the results. See Appendix~C for additional results. Adding \model improves every backbone on every task. This consistency indicates that its benefit is not confined to a particular backbone design or chirality type.

\paragraph{The benefit of \model varies across backbones.}
Fine-tuned UMA is already strong on the central and axial tasks, consistent with its directionally equivariant features which retain information useful for chirality. \model therefore provides smaller but stable gains of about one to three percentage points.
In contrast, Uni-Mol2 and DPA3 carry handedness only implicitly in their scalar node states and benefit substantially more from explicit signed-volume injection.
On aR/aS classification, both improve from near-chance performance (50\%) to above $85\%$, corresponding to gains of nearly 40 percentage points.
These results suggest that for the evaluated backbones, large-scale pretraining neither ensures nor inherently induces mirror-separable scalar representations, while \model complements the chemical knowledge already encoded by the backbone.

\paragraph{Central-chirality designs do not automatically capture axial handedness.}
Models such as Tetra-DMPNN and ChIRo achieve near-perfect (above 99.5\%) central R/S classification but remain close to random guessing on axial aR/aS classification.
In contrast, ChiDeK and the three \model-augmented backbones perform strongly on axial chirality, with all \model variants exceeding $85\%$ for configuration classification.
These comparisons suggest that mechanisms designed for central chirality do not necessarily capture handedness about a stereogenic axis, whereas explicitly modeling reflection-sensitive 3D geometry is effective for axial chirality in our experiments.

\begin{figure*}[t]
    \centering
    \includegraphics[width=0.8\textwidth]{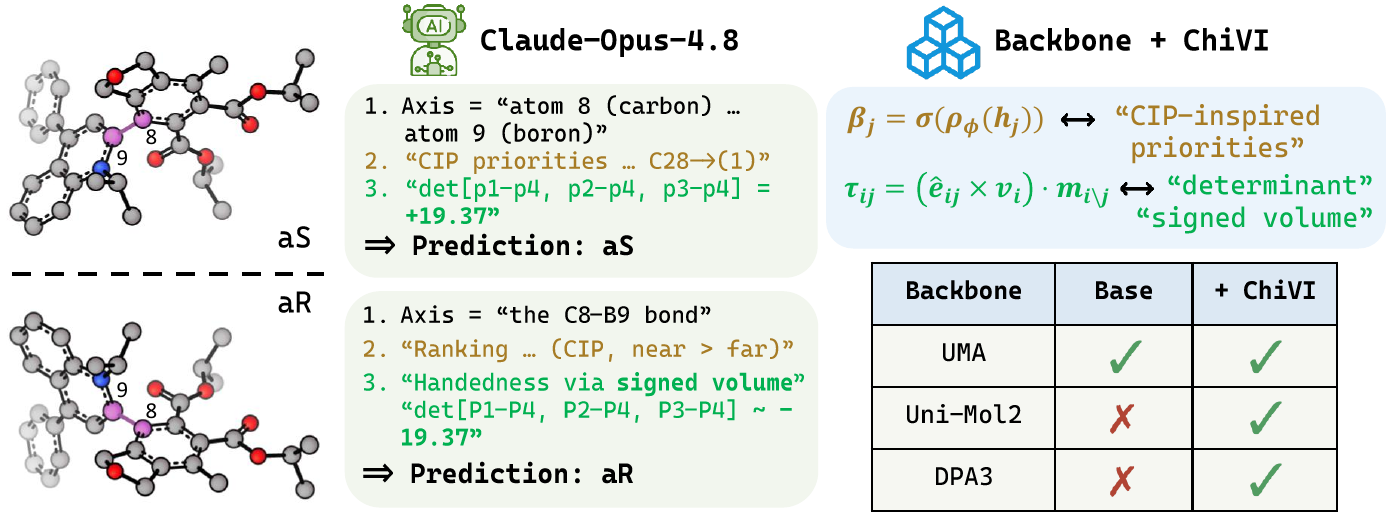}
    \caption{Successful aR/aS assignment for one axial-enantiomer pair. Left: the two enantiomers, with the stereogenic axis (C8--B9) in purple. Center: Claude-Opus-4.8 locates the axis, ranks substituents by CIP priority (brown), and evaluates a signed volume that flips sign between them (green). Right: the corresponding \model quantities and per-backbone correctness.}
    \label{fig:opus}
\end{figure*}

\begin{table*}[htbp!]
    \centering
    \begin{tabular}{cccccc}
        \toprule
        Geometry & Priority & aR/aS Acc. $\uparrow$ & Rank Acc. $\uparrow$ & Rotation-Sign Acc. $\uparrow$ & ECD-Sign Acc. $\uparrow$ \\
        \midrule
        -- & -- & $50.0 \pm 0.8$ & $56.5 \pm 4.3$ & $50.0 \pm 0.8$ & $49.6 \pm 1.6$ \\
        $\checkmark$ & -- & $80.7 \pm 1.4$ & $59.4 \pm 2.0$ & $70.3 \pm 1.0$ & $62.2 \pm 3.5$ \\
        -- & $\checkmark$ & $85.5 \pm 1.7$ & $60.9 \pm 0.0$ & $68.3 \pm 2.4$ & $61.5 \pm 3.6$ \\
        $\checkmark$ & $\checkmark$ & $\mathbf{88.6 \pm 0.5}$ & $\mathbf{62.3 \pm 2.5}$ & $\mathbf{70.8 \pm 0.8}$ & $\mathbf{64.4 \pm 3.8}$ \\
        \bottomrule
    \end{tabular}
    \caption{Ablation of \model on DPA3 using the axial-chirality tasks (\%).}
    \label{tab:ablation_dpa3}
\end{table*}

\paragraph{Augmented foundation models are competitive with specialized chiral architectures.}
All three \model-augmented backbones outperform the strongest specialized baseline on axial ranking, axial optical-rotation sign, and central ECD sign prediction.
UMA already leads on four tasks before augmentation. \model preserves these advantages and additionally attains the highest accuracy on axial ECD, giving the combined UMA+\model framework the best result on five of the seven tasks.
Specialized models retain an advantage on central configuration classification and ranking. Augmented UMA and Uni-Mol2 remain close, whereas DPA3+\model exhibits a larger gap.
Thus, \model adds or strengthens explicit reflection-sensitive features, while the final accuracy still reflects the quality of the underlying backbone's chemical and geometric representations.

\paragraph{General-purpose LLMs perform better on configuration assignment than on chiral property prediction.}

Given recent progress in general-purpose language models, we additionally evaluate two frontier LLMs, GPT-5.6-Sol \cite{singh2026openaigpt5card} and Claude-Opus-4.8 \cite{claude4opus_versions}. Given chirality-stripped SMILES \cite{smiles}, 3D coordinates, and bond connectivity, they achieve at least \(96\%\) accuracy on the sampled central R/S set, and Claude-Opus-4.8 reaches about \(90\%\) on the full axial aR/aS test set. Figure~\ref{fig:opus} presents an illustrative axial assignment. These steps parallel \model's context-dependent substituent weighting and signed-volume construction. 
However, both LLMs trail the strongest molecular models on enantiomer ranking, optical-rotation sign, and ECD sign, which depend on electronic, conformational, or environmental effects. Thus, the evaluated general-purpose LLMs are not a reliable substitute for molecular models on broader chirality-sensitive prediction tasks, underscoring the need for explicit chirality-aware molecular representations. See Appendix~D for more details.

\paragraph{\model yields mirror-separable representations and predictions.}
In Figure~\ref{fig:visual}(a), we examine the learned molecular representations consumed by the task head.
We evaluate the normalized mirror distance \(D_{\theta,\phi}\) defined in Eq.~\ref{eq:normalized_mirror_distance} for enantiomer pairs.
Across both the axial and central tasks, Uni-Mol2 maps mirror pairs to nearly identical representations, with distances ranging from about $10^{-8}$ to $10^{-7}$, whereas adding \model increases the separation to approximately $10^{-2}$--$10^{0}$.
Figure~\ref{fig:visual}(b) shows ECD prediction examples for central and axial enantiomer pairs. DPA3 produces identical peak signs for opposite enantiomers, while DPA3+\model recovers the expected sign reversal.

\subsection{Ablation Study}
We ablate the geometric and priority-weighted components of \model on DPA3 (Table~\ref{tab:ablation_dpa3}). When used alone, the priority-weighted component performs better on aR/aS classification and enantiomer ranking, whereas the geometric component performs better on optical-rotation sign and ECD sign prediction. Neither component therefore dominates across all tasks, and combining them consistently yields the best performance on all four tasks, indicating that they provide complementary information for modeling chirality.

\section{Conclusion}

We introduced \model, a plug-and-play framework that injects signed-volume features into pretrained molecular foundation models through chiral cross-product layers.
Across seven chiral tasks covering central and axial chirality, including two newly constructed datasets, adding \model consistently improves the performance of three representative molecular foundation models. These results show how to combine the transferable chemical knowledge of molecular foundation models with explicit separation of mirror-related molecular representations.
Future work will extend the method to additional chirality types and downstream tasks.

\section*{Acknowledgments}
This work was supported by the National Natural Science Foundation of China (Nos. 62272300, 62672312, and W2623003).


\newcommand{\inmain}{true}









\providecommand{\inmain}{false}  

\ifx\inmain\undefined
  \documentclass{article}
  \usepackage{xspace}
  \usepackage{graphicx}
  \usepackage{amsmath}
  \usepackage{algorithm}
  \usepackage{algorithmic}
  \usepackage{amsfonts}
  \usepackage{booktabs}
  \usepackage[margin=1.8cm]{geometry}
  \usepackage{setspace}
  \setstretch{1.5}
  \begin{document}
\fi

\ifx\inmain\undefined
  \section*{Appendix for \model: Rethinking Molecule-text Alignment in a Round-trip View}
  \addcontentsline{toc}{section}{Appendix for \model}
  \appendix
  \setcounter{section}{0}
  \renewcommand{\thesection}{\Alph{section}}
\else
  \setcounter{section}{0}
  \renewcommand{\thesection}{\Alph{section}}
    \begin{center}
    \Large \textbf{Appendix}
    \end{center}
\fi

\section{A. Datasets}
\label{app:datasets}
We evaluate seven chirality-sensitive tasks spanning central and axial chirality.  All datasets are organized as enantiomer pairs, and the two members of a pair are always assigned to the same partition. Table~\ref{tab:dataset_stats} summarizes the resulting dataset sizes. The numbers outside parentheses count molecules, whereas those in parentheses count enantiomer pairs.
\begin{table*}[htbp!]
    \centering
    \begin{tabular}{llcccc}
        \toprule
        Chirality type & Task & Train & Val & Test & Split \\
        \midrule
        \multirow{3}{*}{Central}
        & R/S configuration       & 55,084 (27,542) & 11,748 (5,874) & 11,680 (5,840) & 70/15/15 \\
        & Docking-affinity ranking & 48,384 (24,192) & 10,366 (5,183) & 10,366 (5,183) & 70/15/15 \\
        & ECD spectrum               & 15,070 (7,535)  & 1,884 (942)    & 1,886 (943)    & 80/10/10 \\
        \midrule
        \multirow{4}{*}{Axial}
        & aR/aS configuration       & 940 (470) & 116 (58) & 120 (60) & 80/10/10 \\
        & Docking-affinity ranking  & 360 (180) & 44 (22)  & 46 (23)  & 80/10/10 \\
        & Optical-rotation sign     & 952 (476) & 120 (60) & 120 (60) & 80/10/10 \\
        & ECD spectrum                 & 952 (476) & 120 (60) & 120 (60) & 80/10/10 \\
        \bottomrule
    \end{tabular}
    \caption{Dataset statistics for the seven downstream tasks.}
    \label{tab:dataset_stats}
\end{table*}

\subsection{Central-chirality datasets}

\paragraph{R/S configuration and docking-affinity ranking.}
The two central-chirality benchmarks use the predefined splits released with ChIRo \cite{adams2022learning}. The configuration task predicts the absolute R/S label of a molecule containing a single tetrahedral stereocenter.  The ranking task compares the docking affinities of the two members of each enantiomer pair.  Pairs are reconstructed from molecule identifiers after removing their stereochemical markers, which prevents the two partners from crossing a split boundary. When multiple conformer records are available, the data loaders use deterministic selection and ordering.

\paragraph{ECD peak prediction.}
The central ECD benchmark is derived from CMCDS \cite{Long2025,spectra}. We normalize each spectrum and discretize it into 20 wavelength positions. Its strict local extrema define three targets: the number of peaks, their ordered positions, and their binary signs. After deduplicating canonical isomeric SMILES, the dataset contains 9,420 enantiomer pairs.  We group the pairs by canonical SMILES with all stereochemical annotations removed, shuffle the groups, and assign them to 80/10/10 train, validation, and test partitions. Consequently, an enantiomer pair and any stereoisomers sharing the same non-isomeric canonical SMILES remain in the same partition.

\subsection{Axial-chirality datasets}

\paragraph{aR/aS configuration.}
We construct an axial-configuration benchmark from ACMP \cite{Shi2026LearningMC}, with molecule-level aR/aS labels assigned by chemical experts. We retain 588 pairs for which the annotated stereogenic-axis sites and the molecule-level configuration labels are consistent. A fixed pair-level split assigns 470, 58, and 60 pairs to the train, validation, and test partitions, respectively.

\paragraph{Docking-affinity ranking.}
The axial ranking benchmark uses docking results for the 4JBV target. We retain a pair only when both enantiomers have non-empty docking results, the standard deviation of repeated results on each side does not exceed 1.0~kcal/mol, and the absolute difference between the two side-averaged affinities is at least 0.3~kcal/mol. We additionally discard pairs for which both averaged affinities are positive. These filters leave 225 pairs, which are split at the pair level into 180/22/23 train, validation, and test pairs. With only 23 test pairs, changing the ranking of one pair shifts test accuracy by about 4.3 percentage points, so small differences between models should be interpreted cautiously.

\paragraph{Optical-rotation sign and ECD peak prediction.}
The two remaining axial tasks use the same 596 enantiomer pairs from ACMP \cite{Shi2026LearningMC}. The optical-rotation sign task predicts whether the rotation computed at 589.3~nm is positive or negative; the label is reversed for the mirror partner. The ECD task uses the same 20-position peak representation as the central ECD benchmark, with peak count, ordered position, and sign as targets. We shuffle pair indices and use a fixed 80/10/10 pair-level split, producing 476/60/60 train, validation, and test pairs. The stored partitions are disjoint, retain both members of every pair together, and cover all 1,192 molecules.

\section{B. Implementation Details}
\label{app:protocol}
\subsection{Backbone Integration and Parameter Overhead}
We use published baseline scores when they match our experimental setting and otherwise rerun the publicly released implementations. Unless stated otherwise, reported values summarize three independent runs. All models are implemented in PyTorch \citep{pytorch} and trained on NVIDIA RTX 4090 GPUs.

For a requested number of injections, we place the \model layers at approximately uniform intervals along the ordered blocks of each pretrained backbone.  Each \model layer augments the intermediate representation emitted by its associated backbone block, and the resulting representation is then passed to the subsequent original block. Models are optimized with AdamW.

Table~\ref{tab:parameter_overhead} reports the parameter overhead of the \model configuration. The backbone count refers to the component actually wrapped by \model and excludes task-specific prediction heads. Across the three backbones, \model increases the parameter count by less than $2.3\%$, keeping the module lightweight and suggesting limited additional training and inference cost.

\begin{table*}[htbp]
    \centering
    \begin{tabular}{lccc}
        \toprule
        Model & Wrapped backbone & \model parameters & Overhead \\
        \midrule
        UMA-s-1p1        & 146.53M & 50.18K  & 0.0342\% \\
        DPA3-Omol-Large  & 19.15M  & 429.83K & 2.2441\% \\
        Uni-Mol2-164M    & 164.08M & 3.65M   & 2.2234\% \\
        \bottomrule
    \end{tabular}
    \caption{Parameter overhead of \model.}
    \label{tab:parameter_overhead}
\end{table*}

\subsection{Task Objectives and Evaluation Metrics}

\paragraph{Binary classification.}
Central R/S configuration, axial aR/aS configuration, and axial optical-rotation sign are formulated as binary classification tasks. For label $y_i\in\{0,1\}$, logit $z_i$, and probability $p_i=\sigma(z_i)$, we minimize
\begin{equation}
    \mathcal{L}_{\mathrm{BCE}}
    =-\frac{1}{N}\sum_{i=1}^{N}
    \left[y_i\log p_i+(1-y_i)\log(1-p_i)\right].
\end{equation}
We predict $\hat y_i=\mathds{1}[p_i\geq0.5]$ and report
\begin{equation}
    \mathrm{Acc}=\frac{1}{N}\sum_{i=1}^{N}
    \mathds{1}[\hat y_i=y_i].
\end{equation}

\paragraph{Pairwise ranking.}
For enantiomer pair $i$, let $a_i^{(1)}$ and $a_i^{(2)}$ be the reference docking affinities, $\hat a_i^{(1)}$ and $\hat a_i^{(2)}$ the predicted values, and $s_i=\operatorname{sign}(a_i^{(1)}-a_i^{(2)})$. We combine a per-molecule regression loss with a pairwise margin loss:
\begin{align}
    \mathcal{L}_{\mathrm{mse}}
    &=\frac{1}{2N}\sum_{i=1}^{N}\sum_{k=1}^{2}
      \left(\hat a_i^{(k)}-a_i^{(k)}\right)^2,\\
    \mathcal{L}_{\mathrm{margin}}
    &=\frac{1}{N}\sum_{i=1}^{N}
      \max\!\left(0,m-s_i\left(\hat a_i^{(1)}-
      \hat a_i^{(2)}\right)\right),\\
    \mathcal{L}_{\mathrm{rank}}
    &=\mathcal{L}_{\mathrm{mse}}
      +\lambda_{\mathrm{rank}}\mathcal{L}_{\mathrm{margin}},
      \qquad m=0.3.
\end{align}
Rank accuracy measures strict ordering agreement:
\begin{equation}
    \mathrm{RankAcc}=\frac{1}{N}\sum_{i=1}^{N}
    \mathds{1}\!\left[
    \left(\hat a_i^{(1)}-\hat a_i^{(2)}\right)
    \left(a_i^{(1)}-a_i^{(2)}\right)>0\right].
\end{equation}
Thus, a predicted tie is counted as incorrect.

\paragraph{ECD peak prediction.}
Following ECDFormer \cite{spectra}, we represent each normalized spectrum by the strict local extrema of a 20-position sequence. Molecule $i$ has peak count $n_i$, ordered position $q_{it}\in\{0,\ldots,19\}$, and binary sign $y_{it}\in\{0,1\}$.  The central and axial tasks use 9 and 7 peak slots, respectively; padded slots are excluded through the active set $\mathcal{A}=\{(i,t)\mid 0\leq t<n_i\}$, with
$M=|\mathcal{A}|$. The factorized objectives are
\begin{align}
    \mathcal{L}_{\mathrm{num}}
    &=\frac{1}{N}\sum_i
      \operatorname{CE}(\mathbf{z}^{\mathrm{num}}_i,n_i),\\
    \mathcal{L}_{\mathrm{pos}}
    &=\frac{1}{M}\sum_{(i,t)\in\mathcal{A}}
      \operatorname{CE}(\mathbf{z}^{\mathrm{pos}}_{it},q_{it}),\\
    \mathcal{L}_{\mathrm{sgn}}
    &=\frac{1}{M}\sum_{(i,t)\in\mathcal{A}}
      \operatorname{CE}(\mathbf{z}^{\mathrm{sgn}}_{it},y_{it}).
\end{align}
We train the reflection-invariant structure predictor with $\mathcal{L}^{\mathrm{struct}}_{\mathrm{ECD}}=\mathcal{L}_{\mathrm{num}}+\mathcal{L}_{\mathrm{pos}}$ and the chirality-sensitive sign predictor with $\mathcal{L}^{\mathrm{sign}}_{\mathrm{ECD}}=\mathcal{L}_{\mathrm{sgn}}$. 
Peak count and position are evaluated by NumRMSE and PosRMSE, respectively. The main paper reports sign accuracy over the ground-truth active slots,
\begin{equation}
    \mathrm{SignAcc}=\frac{1}{M}
    \sum_{(i,t)\in\mathcal{A}}\mathds{1}[\hat y_{it}=y_{it}],
\end{equation}
because only the peak sign reverses between mirror configurations.

\paragraph{ECD visualization.}
\label{app:ecd_reconstruction}

Continuous curves are used only for the examples in Figure~3(b) of the main paper.  Following ECDFormer \cite{spectra}, we render each predicted peak as a Gaussian with a standard deviation of 2\,nm over a $\pm6$\,nm window and apply a three-point moving average. Because the original wavelength arrays are unavailable, the 20 sampled positions are mapped uniformly from 80 to 450\,nm, and the displayed ground-truth curve is obtained by shape-preserving cubic
interpolation. 
Predicted curves combine peak counts and positions from the vanilla DPA3 structure head with signs from the corresponding DPA3 or DPA3+\model sign head. Their amplitudes are set from the ground-truth peak heights and are therefore only a visualization convention.

\subsection{Hyperparameter Search}
\label{app:hyperparameters}

We use grid search to tune the prediction head and optimization settings for all downstream tasks.  Table~\ref{tab:hyperparameter_grid} lists the candidate values. The ranking-loss weight is searched only for the two ranking tasks, whereas the number of injections is searched only for \model-augmented backbones; the remaining search spaces are shared across tasks.

\begin{table*}[htbp]
    \centering
    \begin{tabular}{ll}
        \toprule
        Hyperparameter & Search space \\
        \midrule
        Ranking loss weight $\lambda_{\mathrm{rank}}$
        & $\{0.5,\,1.0,\,2.0\}$ \\
        Head hidden dimension
        & $\{128,\,256,\,512\}$ \\
        Learning rate
        & $\{5\!\times\!10^{-5},\,1\times10^{-4},\,4\!\times\!10^{-4}\}$ \\
        Effective batch size
        & $\{16,\,32,\,64\}$ \\
        Number of \model injections
        & UMA: $\{1,\,2\}$; DPA3/Uni-Mol2: $\{2,\,4,\,6\}$ \\
        Number of epochs
        & $\{10,\, 20,\, 30\}$ \\
        \bottomrule
    \end{tabular}
    \caption{Hyperparameter search space used across the downstream tasks.}
    \label{tab:hyperparameter_grid}
\end{table*}

We achieve effective batch sizes larger than the per-device batch size through gradient accumulation. We select configurations based on the minimum validation loss and report results from three runs with different random seeds.

\section{C. Additional Results}
\label{app:extended_results}

\begin{table*}[htbp]
    \centering
    \begin{tabular}{@{}lcc@{}}
        \toprule
        Dataset & Peak-number RMSE $\downarrow$ & Peak-position RMSE $\downarrow$ \\
        \midrule
        Central ECD & 1.235 & 2.536 \\
        Axial ECD   & 1.088 & 3.462 \\
        \bottomrule
    \end{tabular}
    \caption{ECD peak-structure prediction. Peak-position errors are measured in indices on the 20-point sequence.}
    \label{tab:ecd_structure_results}
\end{table*}

\subsection{ECD Peak Count and Position}
\label{app:ecd_structure_results}

Table~\ref{tab:ecd_structure_results} reports the two reflection-invariant components of ECD prediction.
For each chirality type, we use the corresponding vanilla DPA3 structure predictor trained only with
$\mathcal{L}_{\mathrm{num}}+\mathcal{L}_{\mathrm{pos}}$.
The same predicted count and positions can therefore be combined with either the vanilla or \model sign predictions.

The count error is approximately one peak on both benchmarks.  Enantiomers have the same peak count and positions but opposite peak signs. We therefore use peak-sign accuracy as the chirality-sensitive metric in the main text and report count and position RMSE here as additional spectrum-quality measures.

\subsection{ECD Prediction Examples}

\begin{figure*}[htbp]
    \centering
    \includegraphics[width=\textwidth]{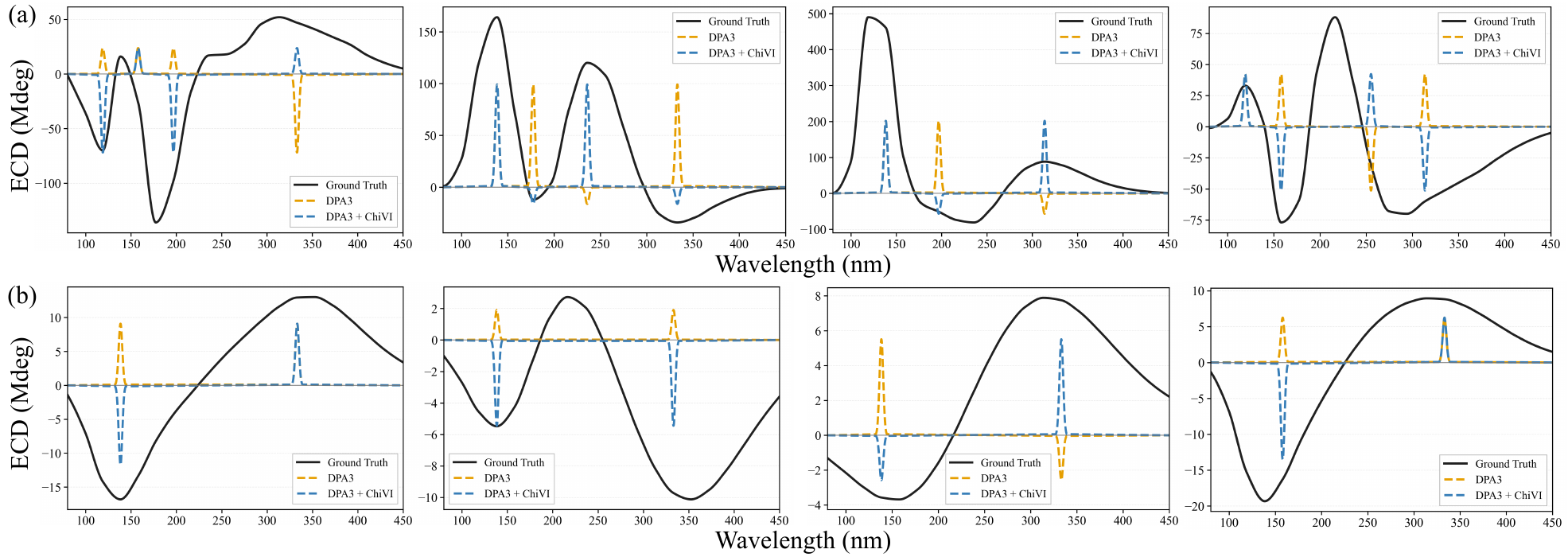}
        \caption{Additional ECD prediction examples of (a) central chirality and (b) axial chirality.}
    \label{fig:ecd_case_more}
\end{figure*}

Figure~\ref{fig:ecd_case_more} presents eight additional representative examples of ECD spectrum predictions, comprising four cases of central chirality and four of axial chirality.

\subsection{Learned Representation Visualization}

\begin{figure*}[t]
    \centering
    \includegraphics[width=\textwidth]{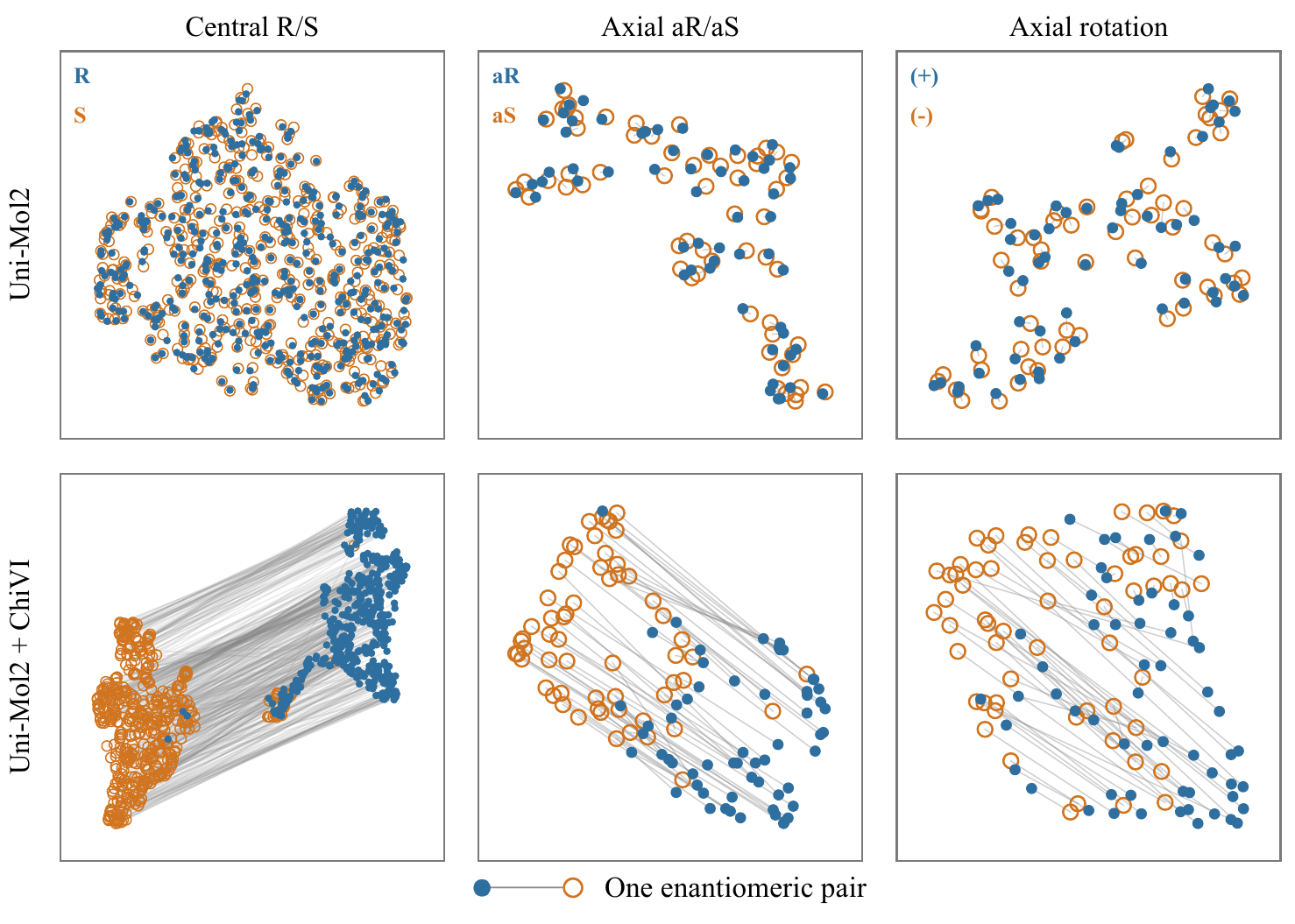}
    \caption{UMAP of the pooled molecular representations consumed by the task heads on three tasks for Uni-Mol2 (top) and Uni-Mol2+\model (bottom).}
    \label{fig:umap}
\end{figure*}

Figure~\ref{fig:umap} demonstrates that Uni-Mol2 maps mirror-image pairs to nearly identical coordinates. In contrast, Uni-Mol2+\model separates the members of each pair, projecting the two configurations into distinct regions. The projections in each panel are fitted independently, as the models and tasks do not share a common representation space.

\subsection{Injection Search with Computational Overhead}
Table~\ref{tab:injection_overhead} compares five injection counts on Uni-Mol2. Two and four injections yield similar mean aR/aS accuracy, with less variation across runs at the selected count of four. Six and twelve injections increase computational cost and reduce mean accuracy.

\begin{table*}[htbp]
    \centering
    \setlength{\tabcolsep}{4pt}
    \begin{tabular}{@{}cccccc@{}}
        \toprule
        Injections & aR/aS Acc.$\uparrow$ & Added params (M) & Infer. (ms/mol) & Train (ms/step) & Memory (GiB) \\
        \midrule
        0     & $50.3 \pm 0.5$  & 0             & 13.54         & 390         & 8.61        \\
        2     & $87.8 \pm 2.1$  & 2.41 (+1.5\%) & 13.95 (+3\%)  & 403 (+3\%)  & 8.69 (+1\%) \\
        4$^*$ & $87.5 \pm 0.8$  & 3.65 (+2.2\%) & 14.42 (+6\%)  & 410 (+5\%)  & 8.82 (+2\%) \\
        6     & $83.9 \pm 3.9$  & 4.88 (+3.0\%) & 14.86 (+10\%) & 419 (+7\%)  & 8.94 (+4\%) \\
        12    & $73.9 \pm 12.1$ & 8.58 (+5.2\%) & 16.00 (+18\%) & 443 (+14\%) & 9.32 (+8\%) \\
        \bottomrule
    \end{tabular}
    \caption{Uni-Mol2+\model aR/aS accuracy (\%) and computational cost by injection count. Zero injection denotes Uni-Mol2 alone. Parentheses give increases relative to this baseline, and $^*$ marks the selected configuration.}
    \label{tab:injection_overhead}
\end{table*}

\section{D. General-Purpose LLM Evaluation}
\label{app:llm_protocol}

\paragraph{Models and evaluation subsets.}
We evaluate GPT-5.6-Sol \cite{singh2026openaigpt5card} and
Claude-Opus-4.8 \cite{claude4opus_versions}. Every request contains exactly one molecule, so an enantiomer and its mirror partner are processed in independent inference calls.  We evaluate all axial test pairs: 60 for aR/aS configuration, 23 for docking-affinity ranking, 60 for optical-rotation sign, and 60 for ECD peak prediction. For each of the three central-chirality tasks, we uniformly sample 100 test-set enantiomer pairs without replacement.

\paragraph{Geometry-only inputs.}
Each prompt contains a non-isomeric SMILES string and an MDL V2000 MolBlock. Before serialization, we remove isomeric-SMILES markers, CIP properties, atom chiral tags, bond-stereo flags, and wedge/dash bond directions.  The MolBlock retains atom identities, connectivity, explicit hydrogens, and the three-dimensional coordinates; adding hydrogens does not alter the source heavy-atom coordinates. Pair identifiers, dataset indices, targets, and the partner molecule are never included in the prompt. Thus, handedness must be inferred from molecular topology and geometry rather than from an explicit
stereochemical annotation.

\paragraph{Inference and scoring.}
Each molecule is sent as one user message, without a system prompt, conversation history, tools, provider-side structured-output constraints, or access to gold labels. We use high reasoning effort, a maximum of 8,192 completion tokens, and one independent inference per molecule. Configuration predictions are returned as R/S or Ra/Sa; optical rotation is returned as a
binary sign at 589~nm; and docking predictions are returned as affinities in kcal/mol for PDB 4JBV, with lower values indicating more favorable binding. For ECD, the models predict the peak count together with 20-bin peak positions and binary peak signs. The scorer extracts and validates the task-specific
JSON object and computes configuration/sign accuracy or enantiomer-pair ranking accuracy as appropriate. ECD sign accuracy is evaluated over the ground-truth active peak slots.

\begin{figure*}[t]
    \centering
    \includegraphics[width=\textwidth]{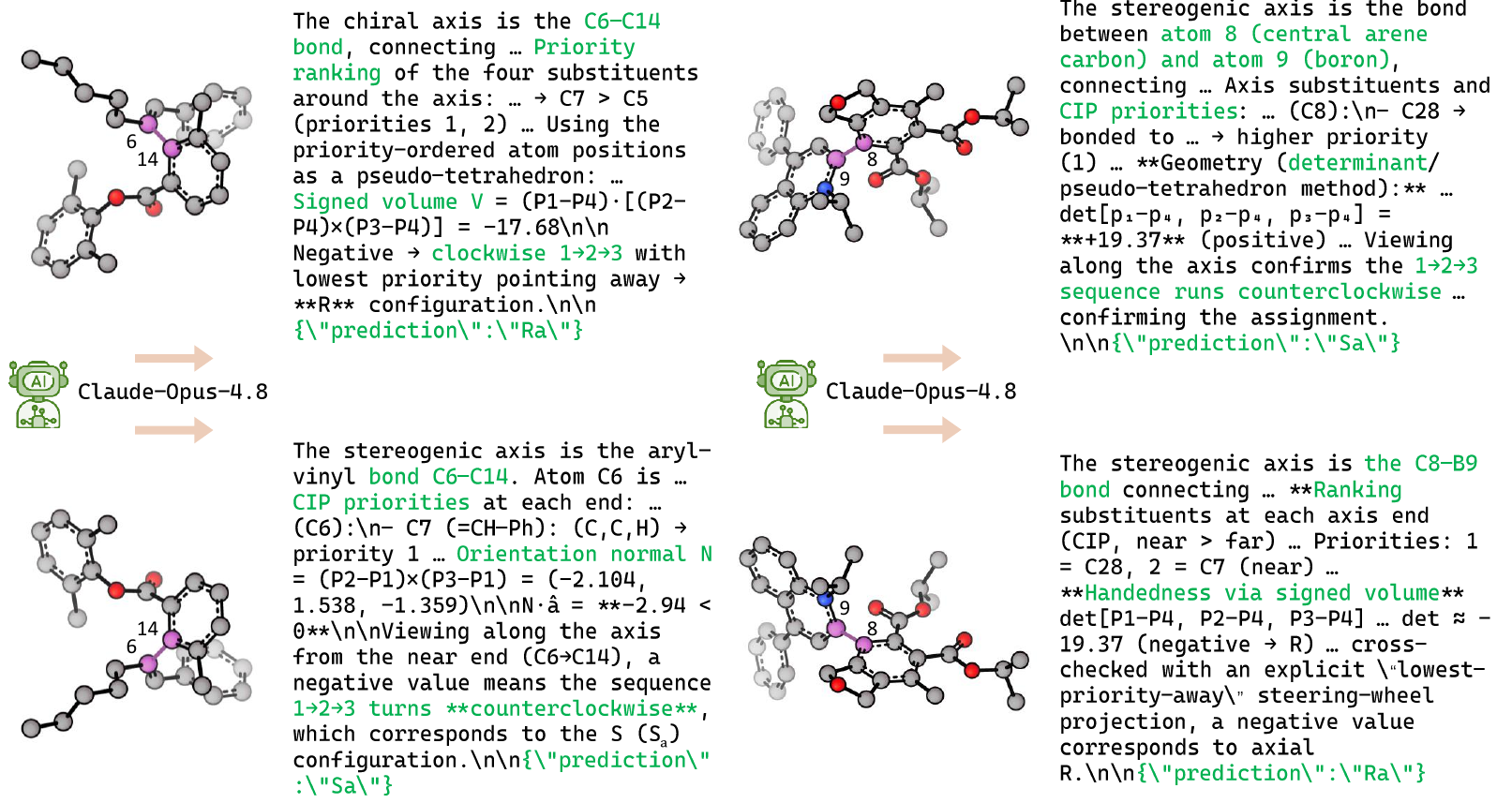}
        \caption{Successful aR/aS assignments by Claude-Opus-4.8 for two axial-enantiomer pairs (left and right columns). The model identifies the stereogenic axis, ranks the substituent paths by CIP priority, and uses a signed triple product to distinguish the mirror configurations. The decisive geometric analysis is highlighted in green.}
    \label{fig:opus-si}
\end{figure*}

\paragraph{Qualitative axial-configuration example.}
Figure~\ref{fig:opus-si} shows two successful axial-enantiomer assignments by Claude-Opus-4.8. The model locates the stereogenic axis, ranks the two substituent paths at each end according to CIP priorities, and evaluates the handedness of the priority-ordered three-dimensional arrangement. In the reported analysis, a signed triple product reverses sign between mirror partners, paralleling the signed-volume construction used by \model.

\paragraph{Task-specific prompts.}
All seven tasks use the geometry-only molecular representation. We reproduce the axial-configuration prompt in full, including its SMILES and MolBlock. For the other six tasks, we provide the task instructions and output requirements, while the molecule-specific SMILES and MolBlock appended to each prompt are omitted for brevity.

\textit{Axial aR/aS configuration (complete prompt).}
\begin{Verbatim}[
    fontsize=\scriptsize,
    breaklines=true,
    breakanywhere=true,
    frame=single,
    framesep=2mm
]
You are given exactly one molecule as a SMILES string and a 3D MDL MolBlock.
All explicit stereochemical tags have been removed. Infer handedness from atom identities, connectivity, and the 3D coordinates.
Treat the MolBlock atom numbering, connectivity, and coordinates as authoritative.
Determine the dataset-level absolute axial configuration of this axially chiral molecule. Use Ra for axial R and Sa for axial S. After thinking, return one JSON object: {"prediction":"Ra"} or {"prediction":"Sa"}.

SMILES
CCCCCC(=Cc1ccccc1)c1c(C)cccc1C(=O)Oc1c(C)cccc1C

MOL_BLOCK
```mol
Molecule
     RDKit          3D

 63 65  0  0  0  0  0  0  0  0999 V2000
   -0.2983    7.0787    0.8346 C   0  0  0  0  0  0  0  0  0  0  0  0
   -0.6706    5.7293    0.2421 C   0  0  0  0  0  0  0  0  0  0  0  0
    0.5472    5.0427   -0.3792 C   0  0  0  0  0  0  0  0  0  0  0  0
    0.2041    3.7193   -1.0720 C   0  0  0  0  0  0  0  0  0  0  0  0
   -0.0884    2.5847   -0.0858 C   0  0  0  0  0  0  0  0  0  0  0  0
   -0.4889    1.2684   -0.7318 C   0  0  0  0  0  0  0  0  0  0  0  0
   -1.7487    0.7954   -0.6256 C   0  0  0  0  0  0  0  0  0  0  0  0
   -2.2448   -0.4741   -1.1678 C   0  0  0  0  0  0  0  0  0  0  0  0
   -2.7131   -0.5515   -2.4844 C   0  0  0  0  0  0  0  0  0  0  0  0
   -3.1741   -1.7659   -2.9984 C   0  0  0  0  0  0  0  0  0  0  0  0
   -3.1743   -2.9067   -2.1972 C   0  0  0  0  0  0  0  0  0  0  0  0
   -2.7178   -2.8332   -0.8821 C   0  0  0  0  0  0  0  0  0  0  0  0
   -2.2582   -1.6198   -0.3667 C   0  0  0  0  0  0  0  0  0  0  0  0
    0.5741    0.4915   -1.4182 C   0  0  0  0  0  0  0  0  0  0  0  0
    0.8036    0.6415   -2.8080 C   0  0  0  0  0  0  0  0  0  0  0  0
    0.0503    1.6092   -3.6850 C   0  0  0  0  0  0  0  0  0  0  0  0
    1.7997   -0.1313   -3.4377 C   0  0  0  0  0  0  0  0  0  0  0  0
    2.5296   -1.0830   -2.7346 C   0  0  0  0  0  0  0  0  0  0  0  0
    2.2893   -1.2661   -1.3792 C   0  0  0  0  0  0  0  0  0  0  0  0
    1.3314   -0.4792   -0.7229 C   0  0  0  0  0  0  0  0  0  0  0  0
    1.1692   -0.7614    0.7181 C   0  0  0  0  0  0  0  0  0  0  0  0
    0.7637   -1.8231    1.1606 O   0  0  0  0  0  0  0  0  0  0  0  0
    1.6998    0.3098    1.4047 O   0  0  0  0  0  0  0  0  0  0  0  0
    1.9263    0.0781    2.7709 C   0  0  0  0  0  0  0  0  0  0  0  0
    0.8917    0.2536    3.7026 C   0  0  0  0  0  0  0  0  0  0  0  0
   -0.5080    0.5830    3.2809 C   0  0  0  0  0  0  0  0  0  0  0  0
    1.1892    0.0913    5.0625 C   0  0  0  0  0  0  0  0  0  0  0  0
    2.4894   -0.2073    5.4772 C   0  0  0  0  0  0  0  0  0  0  0  0
    3.5092   -0.3586    4.5387 C   0  0  0  0  0  0  0  0  0  0  0  0
    3.2435   -0.2068    3.1727 C   0  0  0  0  0  0  0  0  0  0  0  0
    4.3453   -0.3724    2.1690 C   0  0  0  0  0  0  0  0  0  0  0  0
   -0.3160    7.0145    1.9326 H   0  0  0  0  0  0  0  0  0  0  0  0
    0.7111    7.3602    0.5000 H   0  0  0  0  0  0  0  0  0  0  0  0
   -1.0205    7.8379    0.5000 H   0  0  0  0  0  0  0  0  0  0  0  0
   -1.0769    5.0878    1.0380 H   0  0  0  0  0  0  0  0  0  0  0  0
   -1.4199    5.8902   -0.5470 H   0  0  0  0  0  0  0  0  0  0  0  0
    0.9907    5.7219   -1.1222 H   0  0  0  0  0  0  0  0  0  0  0  0
    1.2462    4.8128    0.4384 H   0  0  0  0  0  0  0  0  0  0  0  0
   -0.6843    3.8737   -1.7020 H   0  0  0  0  0  0  0  0  0  0  0  0
    1.0816    3.4215   -1.6647 H   0  0  0  0  0  0  0  0  0  0  0  0
    0.8170    2.4104    0.5141 H   0  0  0  0  0  0  0  0  0  0  0  0
   -0.9501    2.9103    0.5153 H   0  0  0  0  0  0  0  0  0  0  0  0
   -2.4714    1.4209   -0.0811 H   0  0  0  0  0  0  0  0  0  0  0  0
   -2.7182    0.3481   -3.1174 H   0  0  0  0  0  0  0  0  0  0  0  0
   -3.5369   -1.8220   -4.0353 H   0  0  0  0  0  0  0  0  0  0  0  0
   -3.5343   -3.8639   -2.6023 H   0  0  0  0  0  0  0  0  0  0  0  0
   -2.7197   -3.7329   -0.2493 H   0  0  0  0  0  0  0  0  0  0  0  0
   -1.9053   -1.5650    0.6737 H   0  0  0  0  0  0  0  0  0  0  0  0
   -0.5035    2.3206   -3.0547 H   0  0  0  0  0  0  0  0  0  0  0  0
    0.7611    2.1582   -4.3201 H   0  0  0  0  0  0  0  0  0  0  0  0
   -0.6563    1.0548   -4.3201 H   0  0  0  0  0  0  0  0  0  0  0  0
    2.0039    0.0217   -4.5077 H   0  0  0  0  0  0  0  0  0  0  0  0
    3.2922   -1.6868   -3.2484 H   0  0  0  0  0  0  0  0  0  0  0  0
    2.8506   -2.0289   -0.8197 H   0  0  0  0  0  0  0  0  0  0  0  0
   -1.1346    0.7305    4.1729 H   0  0  0  0  0  0  0  0  0  0  0  0
   -0.5027    1.5044    2.6801 H   0  0  0  0  0  0  0  0  0  0  0  0
   -0.9142   -0.2441    2.6801 H   0  0  0  0  0  0  0  0  0  0  0  0
    0.3906    0.2002    5.8111 H   0  0  0  0  0  0  0  0  0  0  0  0
    2.7095   -0.3235    6.5487 H   0  0  0  0  0  0  0  0  0  0  0  0
    4.5290   -0.5988    4.8737 H   0  0  0  0  0  0  0  0  0  0  0  0
    5.3011   -0.5161    2.6941 H   0  0  0  0  0  0  0  0  0  0  0  0
    4.1380   -1.2495    1.5383 H   0  0  0  0  0  0  0  0  0  0  0  0
    4.4050    0.5269    1.5383 H   0  0  0  0  0  0  0  0  0  0  0  0
  1  2  1  0
  2  3  1  0
  3  4  1  0
  4  5  1  0
  5  6  1  0
  6  7  2  3
  7  8  1  0
  8  9  4  0
  9 10  4  0
 10 11  4  0
 11 12  4  0
 12 13  4  0
  6 14  1  0
 14 15  4  0
 15 16  1  0
 15 17  4  0
 17 18  4  0
 18 19  4  0
 19 20  4  0
 20 21  1  0
 21 22  2  0
 21 23  1  0
 23 24  1  0
 24 25  4  0
 25 26  1  0
 25 27  4  0
 27 28  4  0
 28 29  4  0
 29 30  4  0
 30 31  1  0
 13  8  4  0
 20 14  4  0
 30 24  4  0
  1 32  1  0
  1 33  1  0
  1 34  1  0
  2 35  1  0
  2 36  1  0
  3 37  1  0
  3 38  1  0
  4 39  1  0
  4 40  1  0
  5 41  1  0
  5 42  1  0
  7 43  1  0
  9 44  1  0
 10 45  1  0
 11 46  1  0
 12 47  1  0
 13 48  1  0
 16 49  1  0
 16 50  1  0
 16 51  1  0
 17 52  1  0
 18 53  1  0
 19 54  1  0
 26 55  1  0
 26 56  1  0
 26 57  1  0
 27 58  1  0
 28 59  1  0
 29 60  1  0
 31 61  1  0
 31 62  1  0
 31 63  1  0
M  END
```
\end{Verbatim}

\textit{Axial docking affinity.}
\begin{Verbatim}[
    fontsize=\scriptsize,
    breaklines=true,
    breakanywhere=true,
    frame=single,
    framesep=2mm
]
You are given exactly one molecule as a SMILES string and a 3D MDL MolBlock.
All explicit stereochemical tags have been removed. Infer handedness from atom identities, connectivity, and the 3D coordinates.
Treat the MolBlock atom numbering, connectivity, and coordinates as authoritative.
Estimate the AutoDock Vina docking score of this axially chiral ligand against PDB 4JBV (Toxoplasma gondii calcium-dependent protein kinase 1, TgCDPK1). The original benchmark used a docking box centered at [10, 16, 61] with x/y/z radii [10, 14, 12] and exhaustiveness 24. Report the score in kcal/mol; lower values indicate more favorable docking. After thinking, return one JSON object, for example: {"affinity":-7.35}.
\end{Verbatim}

\textit{Axial optical-rotation sign.}
\begin{Verbatim}[
    fontsize=\scriptsize,
    breaklines=true,
    breakanywhere=true,
    frame=single,
    framesep=2mm
]
You are given exactly one molecule as a SMILES string and a 3D MDL MolBlock.
All explicit stereochemical tags have been removed. Infer handedness from atom identities, connectivity, and the 3D coordinates.
Treat the MolBlock atom numbering, connectivity, and coordinates as authoritative.
Predict the sign of its optical rotation at 589 nm. After thinking, return one JSON object: {"prediction":1} for positive/dextrorotatory rotation, or {"prediction":0} for negative/levorotatory rotation.
\end{Verbatim}



\textit{Axial ECD spectrum.}
\begin{Verbatim}[
    fontsize=\scriptsize,
    breaklines=true,
    breakanywhere=true,
    frame=single,
    framesep=2mm
]
You are given exactly one axially chiral molecule as a SMILES string and a 3D MDL MolBlock.
All explicit stereochemical tags have been removed. Use atom identities, connectivity, and the 3D coordinates as authoritative.
Predict its discretized electronic circular dichroism (ECD) spectrum from 80 to 450 nm.

Output schema:
- num: the number of ECD peaks, an integer from 0 through 6.
- position: exactly 7 integers. For an active peak, class k represents [80+18.5*k, 80+18.5*(k+1)) nm; class 19 includes 450 nm. Active classes must be strictly increasing with wavelength.
- height: exactly 7 integers aligned with position; 1 means a positive ECD peak and 0 means a negative ECD peak.
- Every position and height slot at or after num must be -1 padding.

You may show your reasoning. End the response with exactly one result block in this form:
<res>{"num":3,"position":[3,6,16,-1,-1,-1,-1],"height":[1,1,0,-1,-1,-1,-1]}</res>
\end{Verbatim}

\textit{Central R/S configuration.}
\begin{Verbatim}[
    fontsize=\scriptsize,
    breaklines=true,
    breakanywhere=true,
    frame=single,
    framesep=2mm
]
You are given exactly one molecule as a SMILES string and a 3D MDL MolBlock.
All explicit stereochemical tags have been removed. Infer handedness from atom identities, connectivity, and the 3D coordinates.
Treat the MolBlock atom numbering, connectivity, and coordinates as authoritative.
Determine the absolute configuration of the molecule's single tetrahedral stereogenic center. After thinking, return one JSON object: {"prediction":"R"} or {"prediction":"S"}.
\end{Verbatim}

\textit{Central docking affinity.}
\begin{Verbatim}[
    fontsize=\scriptsize,
    breaklines=true,
    breakanywhere=true,
    frame=single,
    framesep=2mm
]
You are given exactly one molecule as a SMILES string and a 3D MDL MolBlock.
All explicit stereochemical tags have been removed. Infer handedness from atom identities, connectivity, and the 3D coordinates.
Treat the MolBlock atom numbering, connectivity, and coordinates as authoritative.
Estimate the AutoDock Vina docking score of this centrally chiral ligand against PDB 4JBV (Toxoplasma gondii calcium-dependent protein kinase 1, TgCDPK1). The original benchmark used a docking box centered at [10, 16, 61] with x/y/z radii [10, 14, 12] and exhaustiveness 24. Report the score in kcal/mol; lower values indicate more favorable docking. After thinking, return one JSON object, for example: {"affinity":-7.35}.
\end{Verbatim}

\textit{Central ECD spectrum.}
\begin{Verbatim}[
    fontsize=\scriptsize,
    breaklines=true,
    breakanywhere=true,
    frame=single,
    framesep=2mm
]
You are given exactly one centrally chiral molecule as a SMILES string and a 3D MDL MolBlock.
All explicit stereochemical tags have been removed. Use atom identities, connectivity, and the 3D coordinates as authoritative.
Predict its discretized electronic circular dichroism (ECD) spectrum from 80 to 450 nm.

Output schema:
- num: the number of ECD peaks, an integer from 0 through 8.
- position: exactly 9 integers. For an active peak, class k represents [80+18.5*k, 80+18.5*(k+1)) nm; class 19 includes 450 nm. Active classes must be strictly increasing with wavelength.
- height: exactly 9 integers aligned with position; 1 means a positive ECD peak and 0 means a negative ECD peak.
- Every position and height slot at or after num must be -1 padding.

You may show your reasoning. End the response with exactly one result block in this form:
<res>{"num":3,"position":[3,6,16,-1,-1,-1,-1,-1,-1],"height":[1,1,0,-1,-1,-1,-1,-1,-1]}</res>
\end{Verbatim}


\ifx\inmain\undefined
  \end{document}
\fi

\bibliography{aaai2027}


\end{document}